\documentclass[letterpaper,10pt,conference]{ieeeconf}
\IEEEoverridecommandlockouts
\usepackage{amsmath,amssymb}
\usepackage{cite}
\usepackage{graphicx}
\usepackage{url}
\usepackage[hidelinks]{hyperref}
\usepackage{array}
\usepackage{xcolor}

\title{\LARGE\bf GaitDiffusion: Diffusion-based Gait Generation Conditioned on Parkinson's Severity%
\thanks{This work has been partially supported by the DeepSelf project, Deutsche Forschungsgemeinschaft (DFG) under the Priority Programme 'The Active Self' (SPP 2134), grant number 467045002. DB was funded by the JAE-intro program, Spanish National Research Council. DRC was funded by the Momentum program, Spanish National Research Council.}}

\author{
    Damián Benasco, 
    Abián Torres, 
    David Rodriguez-Cianca, and
    Pablo Lanillos\\[0.5ex]
  \textit{Neuro AI and Robotics group, Cajal Neuroscience Center,}\\
  \textit{Spanish National Research Council (CSIC), Madrid, Spain.}
}

\begin{document}
\maketitle

\begin{abstract}

Generating full-body gait that reflects Parkinson's disease severity is challenging due to its heterogeneity and the complex underlying causes. Moreover, clinical motion datasets are small and imbalanced. We present GaitDiffusion, a generative model for synthesizing full-body pathological gait conditioned on an ambulatory medical scale, i.e., the Unified Parkinson's Disease Rating Scale. GaitDiffusion is a two-stage latent diffusion framework, where i) a convolutional variational autoencoder compresses motion into a compact latent space with embedded clinical structure, and ii) a Diffusion Transformer denoises the resulting latents with classifier-free guidance towards the right severity level. A range-of-motion (ROM) loss supervises sagittal joint amplitudes in the decoded motion, endorsing realistic gait patterns. We evaluated the model under the multi-site CARE-PD dataset and compared against other methods in the literature. Results show that GaitDiffusion achieves a mean sagittal lower-limb ROM that decreases monotonically with severity, with a mean absolute relative ROM error of 5.3\% and yields 84.4\% correct severity classification with a classifier trained on real gait and tested on generated synthetic gaits. GaitDiffusion performs competitively with state-of-the-art non-diffusion approaches while providing a more parsimonious, easy-to-train, and extendable model, as its continuous latent representation enables differentiable biomechanical supervision, such as ROM.

\end{abstract}

\section{Introduction}
\label{sec:intro}

Access to representative pathological gait trajectories can help assess assistance strategies across different motor impairments, while supporting the longer-term goal of personalizing robotic assistance to the capabilities of a given user \cite{zhang2017human}. For instance, in walking rehabilitation or assistance using lower-limb exoskeletons, people's motor capabilities and gait patterns can differ substantially from those of healthy individuals. However, many exoskeleton controllers rely on predefined joint trajectories, often derived from unimpaired
gait~\cite{vallery2008reference}. Although normative
references can be appropriate when the therapeutic goal is to encourage a more physiological walking pattern, they do not necessarily represent the movements that a patient can produce or the compensatory strategies that an assistive device must accommodate. In particular, reduced joint excursion, asymmetry, altered timing, and inter-patient variability~\cite{mirelman2019gait} may be poorly represented if controller development and evaluation rely only
on healthy walking data.

This limitation is especially relevant to data-driven control methods, including reinforcement learning (RL), whose behavior depends on the states, interactions, and objectives represented during training.
Exposing a controller only to unimpaired gait may leave it insufficiently prepared for the kinematic variability encountered in clinical users ~\cite{chavarrias2025adaptive}. In contrast, impairment-dependent motion data could be used to construct more representative simulation scenarios, define motion-related training objectives, and evaluate a policy across different gait patterns. 

Unfortunately, obtaining pathological gait data at sufficient scale remains a major challenge. Motion capture provides recordings of actual patient movement, but collecting diverse, clinically annotated trajectories is costly and particularly difficult for individuals with more pronounced mobility limitations \cite{david2023human}. Biomechanical-model-based trajectories offer a controllable alternative, but their ability to represent heterogeneous impairments depends on the assumptions and parameters selected. 

Data-driven generative models offer a complementary approach by learning from recorded motion to synthesize additional gait sequences~\cite{bamani2026diffusiongait}. Transformer and diffusion-based approaches, in conjunction with Variational Autoencoding, have shown the potential of learned representations for human-motion generation
~\cite{petrovich2021actor,tevet2022humanmdm, zhang2024motiondiffuse}. Recent studies have explored controllable realistic gait synthesis by generating lower-limb kinematics across walking speeds~\cite{dinesh2026generating}, full-body kinematics and ground reaction forces across running speeds~\cite{tan2025gaitdynamics}, and trajectories specified by gait parameters such as step length~\cite{benasco2026diffusionbasedgenerationgaittrajectories}. Interestingly, generative modeling has also been investigated in pathological gait applications. For instance, DiffuseGaitNet~\cite{rezvani2025diffusegaitnet} focused on assessing Parkinson's disease (PD) severity through diffusion-generated gait imagery. Other approaches investigated pathology-motion disentanglement~\cite{wan2026diffusion}---by splitting motion from pathology characteristics---and pathology-preserving motion synthesis~\cite{chandrasekaran2026llm}. These studies illustrate different ways to control gait synthesis and motivate a model that combines full-body kinematics, clinical severity conditioning, and explicit biomechanical supervision.

Parkinson's disease (PD) is a particularly relevant case for
pathology-aware gait generation, as it involves alterations
in stride length, joint-motion amplitude, arm swing, and
posture, with substantial variability across patients and
levels of impairment~\cite{mirelman2019gait}. Capturing this diversity is challenging with conventional gait references, motivating the development of generative models capable of synthesizing clinically representative movement patterns of this population. An illustrative state-of-the-art approach for generating synthetic Parkinsonian gait is GAITGen~\cite{adeli2025gaitgen}. This Transformer-based architecture shows the potential of synthetic motion generation to improve
downstream severity estimation, i.e., improve pathology severity classification through gait despite data scarcity. The authors combine disentangled motion and pathology representations through
a conditional residual vector-quantized variational
autoencoder (RVQ-VAE), followed by a Mask Transformer
and a Residual Transformer for hierarchical motion
generation. The most interesting feature of this design is the possibility of motion--pathology recombination to generate novel samples, but it relies on discrete motion quantization and multiple specialized generative components. Selecting discrete motion tokens makes it harder to use biomechanical properties measured on the decoded gait to guide the generator during training.
 
\begin{figure}[t]
\centering
\includegraphics[width=0.48\textwidth]{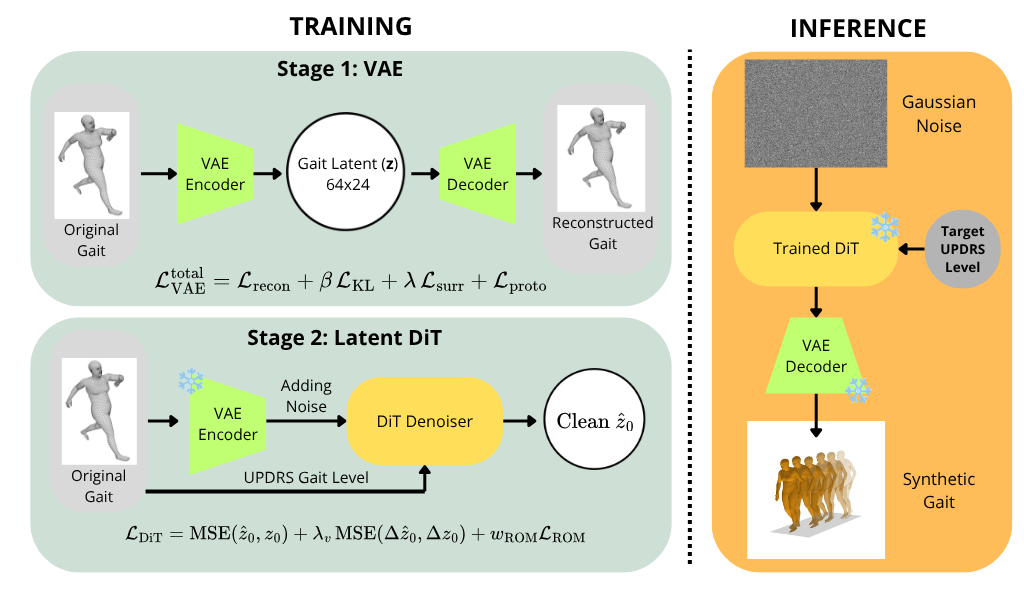}
\caption{\textbf{Overview of GaitDiffusion.} The model generates full-body
Parkinsonian gait conditioned on a UPDRS gait score $c\in\{0,1,2,3\}$.
In Stage 1, a 1D convolutional variational autoencoder (VAE) compresses
each 263-dimensional motion sequence into a continuous latent
$\mathbf{z}\in\mathbb{R}^{64\times24}$.
In Stage 2, a Diffusion Transformer (DiT) denoises the latent using the
target gait score as conditioning through AdaLN-Zero. During training,
a range-of-motion (ROM) loss supervises sagittal hip, knee, and ankle
excursions in the decoded motion. At inference, classifier-free guidance
strengthens conditioning on the target score, and the VAE decoder
converts the generated latent into a full-body gait sequence.}
\label{fig:pipeline}
\vspace{-12pt}
\end{figure}

This paper presents \textcolor{violet}{GaitDiffusion}\footnote{For reproducibility, the code and the experiments can be found at~\url{https://github.com/neuro-ai-robotics/gait-diffusion-parkinson}}, a diffusion-based architecture, depicted in Fig. \ref{fig:pipeline}, for generating full-body gait trajectories
conditioned on Parkinsonian gait impairment severity.
Unlike GAITGen, our approach adopts a more streamlined generative architecture that combines a convolutional variational autoencoder (VAE) with a single Diffusion Transformer operating on continuous latent representations~\cite{ho2020denoising,tevet2022humanmdm,peebles2023scalable}.
By avoiding discrete motion tokenization, this formulation
allows direct biomechanical supervision of the generated
trajectories through a differentiable range-of-motion
(ROM) loss. Specifically, the proposed loss guides the
model to reproduce the sagittal hip, knee, and ankle
joint amplitudes observed across different levels of
gait impairment. We evaluate GaitDiffusion on four cohorts of the CARE-PD dataset~\cite{adeli2025carepd}, assessing the biomechanical fidelity, distributional quality, and clinical conditioning of the generated gait trajectories using previous methods in the literature as a reference.

\section{Materials and Methods}
\label{sec:methods}
Figure~\ref{fig:pipeline} summarizes the GaitDiffusion pipeline for
generating full-body gait conditioned on UPDRS gait scores. It consists of two stages: (1) a 1D convolutional variational autoencoder (VAE) that compresses the high-dimensional gait sequences into a low-dimensional latent representation, and (2) a latent diffusion model that generates new latent codes conditioned on the UPDRS class, which are then decoded back into gait sequences using the frozen weights of the VAE decoder.

%Given a gait sequence $\mathbf{x} \in \mathbb{R}^{T \times D}$ of length $T$ and dimensionality $D$ with clinical severity label $c_p$ (e.g., UPDRS-gait levels $c_p\in \{0, 1, 2, 3\}$), we aim to learn a generative model that produces synthetic gait sequences conditioned on the clinical severity. The proposed framework consists of two stages: (1) a 1D convolutional variational autoencoder (VAE) that compresses the high-dimensional gait sequences into a low-dimensional latent representation $\mathbf{z} \in \mathbb{R}^{64 \times 24}$ (64 channels, 24 timesteps, achieved via $4\times$ temporal downsampling from the 96-frame input), and (2) a latent diffusion model that generates new latent codes conditioned on the UPDRS class, which are then decoded back into gait sequences using the frozen weights of the VAE decoder.

\begin{table*}[!t]
\centering
\caption{Evaluation protocols.}
\label{tab:protocols}
\footnotesize
\setlength{\tabcolsep}{4pt}
%\boxsize
\begin{tabular}{@{}>{\raggedright\arraybackslash}p{0.16\textwidth}
                   >{\raggedright\arraybackslash}p{0.20\textwidth}
                   >{\raggedright\arraybackslash}p{0.23\textwidth}
                   >{\raggedright\arraybackslash}p{0.15\textwidth}
                   >{\raggedright\arraybackslash}p{0.18\textwidth}@{}}
\hline
\textbf{Experiment} & \textbf{Training data}
& \textbf{Real test data} & \textbf{Synthetic test data}
& \textbf{Metrics} \\
\hline
\textbf{Four-cohort generation}
& CARE-PD, 86 participants
& 24 held-out participants, 3,634 windows 
& 1,000 windows per UPDRS score
& ROM, DTW, precision, recall, diversity ratio, AVE, AAMD, ASMD \\
\hline
\textbf{PD-GaM benchmark}
& PD-GaM, 22 participants
& 8 held-out participants, 2,646 windows
& 1,000 windows per UPDRS score
& AVE, AAMD, ASMD \\
\hline
\textbf{Severity classification}
& Random forest on pooled CARE-PD windows (86 training)
& 10-fold cross-validation on pooled real windows (TRTR)
& 1,000 windows per UPDRS score (TRTS)
& Overall and per-score accuracy \\
\hline
\textbf{Component ablation}
& CARE-PD, 86 participants
& Four-cohort holdout for ROM and DTW
& Generated gait, same TRTS protocol
& ROM error and ordering, DTW, TRTS \\
\hline
\end{tabular}
\end{table*}

\subsection{Clinical Gait Data \& Experiments}
We trained and evaluated GaitDiffusion using two protocols. First, with the four cohorts of the CARE-PD dataset with their annotated UPDRS-gait scores~\cite{adeli2025carepd}. UPDRS-gait scores in the dataset are 0 (normal), 1 (slight), 2 (mild), and 3 (moderate). We use these scores as prediction targets for learning the latent representation and as conditioning labels for the diffusion model. Second, to allow fair comparison with other literature approaches~\cite{adeli2025gaitgen}, we alternatively trained GaitDiffusion exclusively on 22 participants from one of the cohorts of CARE-PD (PD-GaM dataset) and evaluated it on the 8 held-out participants from the same cohort. Furthermore, we evaluated successful classification of severity in synthetic gait generation and the components ablation using the CARE-PD dataset. Table \ref{tab:protocols} summarizes the experiments, with the training data used and the metrics evaluated.

In particular, the full CARE-PD dataset protocol subject-level split contains 86 training and 24 held-out subjects: BMCLab (19/4), PD-GaM (22/8), 3DGait (34/9), and T-SDU-PD (11/3), where the numbers indicate training/test subjects. We convert Skinned Multi-Person Linear (SMPL) sequences~\cite{loper2015smpl} to the 263-dimensional HumanML3D representation~\cite{guo2022generating}, which encodes root motion, local joint positions, 6D rotations, joint velocities, and foot contacts. We resample sequences to 30\, fps and extract 96-frame windows (3.2\,s) with a 48-frame stride (50\% overlap). We use sliding windows without cycle segmentation because gait event detection can be unreliable in people with Parkinson's disease and temporal irregularity is itself clinically informative. We normalize each channel using the four-cohort training split mean and standard deviation, with a floor on the standard deviation to protect against near-zero values.

\subsection{Metrics}
\label{sec:metrics}
We evaluated generated gait across five dimensions:
\begin{enumerate}
    \item 
    \textbf{Mean waveform agreement.} We use Dynamic Time Warping (DTW) to assess how closely the mean sagittal hip, knee, and ankle angle trajectories of generated gait follow those of real gait at each UPDRS gait score. The alignment allows small shifts in timing within a band of 10\% of the window length.
 \item 
\textbf{Biomechanical plausibility.} We use range of motion (ROM) to assess how far the hip, knee, and ankle move in the sagittal plane. For each joint and window, ROM is the difference between the maximum and minimum angles. Cross-class ordering of these biomarkers is the primary signal of UPDRS conditioning \cite{mirelman2019gait}.
  \item 
\textbf{Motion metrics.} We use three proposed metrics in~\cite{adeli2025gaitgen} to compare real and generated gait. Average Variance Error (AVE) compares how much joint positions vary within windows, pooling all UPDRS gait scores. Absolute Arm Swing Mean Difference (AAMD) measures the difference in swing of the less mobile arm, and Absolute Stooped Posture Mean Difference (ASMD) uses the vertical neck-to-pelvis distance as a measure of stoop. Both measures are normalized by leg length, and computed within each UPDRS score and averaged across scores.

\item 
\textbf{Distributional coverage and diversity.} We assess how well the generated gait represents the variety of real gait in the VAE feature space. Precision measures how much generated gait falls within the range of real gait, and recall measures how much real gait the generated samples cover. We estimate both using three nearest neighbors. The diversity ratio is the average distance between pairs of generated samples divided by the average distance between pairs of real samples.

\item
\textbf{Conditioning performance.} A random forest uses features from the same frozen VAE for real and generated gait windows. Train-on-real, test-on-synthetic (TRTS) measures agreement between the classifier's predictions and the UPDRS scores requested at generation. Train-on-real, test-on-real (TRTR) uses 10-fold cross-validation on real windows.

\end{enumerate}

\subsection{GaitDiffusion architecture}
\subsubsection{\textbf{Stage 1}: Variational Autoencoder}

The VAE compresses gait motion windows $\mathbf{x} \in \mathbb{R}^{263 \times 96}$ into a low-dimensional latent space $\mathbb{R}^{64 \times 24}$ via a 1D convolutional encoder $q_\phi(\mathbf{z}|\mathbf{x})$ and reconstructs the input through a decoder $p_\theta(\mathbf{x}|\mathbf{z})$. The latent space is shaped by three complementary objectives: fidelity to the original motion, separability by clinical severity, and compactness of per-class distributions.

\paragraph{Standard VAE Loss}
The encoder parametrizes a Gaussian posterior $\mathcal{N}(\boldsymbol{\mu}_\phi(\mathbf{x}), \boldsymbol{\sigma}_\phi^2(\mathbf{x}))$, from which $\mathbf{z}$ is sampled via the reparametrization trick \cite{kingma2022VAE}. The standard VAE objective $\mathcal{L}_{\text{VAE}}$ in \eqref{eq:vae_loss} combines a reconstruction term with a Kullback-Leibler (KL) divergence regularizer:
\begin{equation}
\begin{aligned}
      \resizebox{0.9\columnwidth}{!}{$\displaystyle
\mathcal{L}_{\mathrm{VAE}}
 = \underbrace{\mathbb{E}_{q_\phi(\mathbf{z}\mid\mathbf{x})}
       [\|\mathbf{x}-p_\theta(\mathbf{x}\mid\mathbf{z})\|_2^2]}_{\mathcal{L}_{\mathrm{recon}}} 
  + \beta\,\underbrace{D_{\mathrm{KL}}\bigl(
       q_\phi(\mathbf{z}\mid\mathbf{x})\,\|\,\mathcal{N}(\mathbf{0},\mathbf{I})
       \bigr)}_{\mathcal{L}_{\mathrm{KL}}}.
$}
      \end{aligned}
\label{eq:vae_loss}
\end{equation}
where $\beta$ is kept small to preserve pathological gait features that would otherwise be smoothed away by aggressive KL regularization.

\paragraph{Surrogate Severity-level Classifier}
To enforce that the latent space carries clinically relevant structure, a lightweight classifier head $f_\psi$ is trained on the mean-pooled latent vector $\bar{\mathbf{z}} = \frac{1}{L}\sum_{\ell=1}^{L} \mathbf{z}_\ell \in \mathbb{R}^d$ to predict the UPDRS-gait score $c_p$ of each window:
\begin{equation}
\mathcal{L}_{\mathrm{surr}} = \text{CrossEntropy}\bigl(f_\psi(\bar{\mathbf{z}}), c_p\bigr).
\label{eq:surr_loss}
\end{equation}

\paragraph{Class-Prototype Loss}
Each severity class $k$ has a learnable prototype $\mathbf{c}_k$~\cite{morlock2020madvae}, trained jointly with the encoder. For each training window $i$, we summarize the encoder’s output across time as \(\bar q_i\). The first term brings this summary closer to the prototype for its class. The second term pushes pairs of prototypes apart when their distance is less than one.

%\subsubsection{Class-Prototype Loss}
%To further sharpen per-class structure, each severity class $k$ is assigned a learnable prototype vector $\mathbf{c}_k \in \mathbb{R}^d$~\cite{morlock2020madvae}, randomly initialized and optimized via gradient descent alongside the encoder. The prototype operates on the mean-pooled latent $\bar{\mathbf{z}} \in \mathbb{R}^d$ rather than the full spatio-temporal code, leaving the KL divergence free to regularize per-timestep dynamics independently. A two-term loss pulls each sample toward its class prototype while repelling prototypes apart:

\begin{equation}
\begin{aligned}
\resizebox{1.0\columnwidth}{!}{$\displaystyle
\mathcal{L}_{\mathrm{proto}}=\gamma_{\mathrm{prox}}\sum_i D_{\mathrm{KL}}\!\left(\bar q_i\,\|\,\mathcal N(\mathbf c_{y_i},\mathbf I)\right)+\gamma_{\mathrm{dist}}\sum_{k\neq l}\left[\max\!\left(0,1-\|\mathbf c_k-\mathbf c_l\|_2\right)\right]^2.
$}
\end{aligned}
\label{eq:proto_loss}
\end{equation}
Here, \(y_i\) is the UPDRS class label of training window \(i\), and \(c_{y_i}\) is its class prototype.
\paragraph{Total VAE Objective}
The complete VAE training loss \eqref{eq:vae_total} is the sum of all four terms:
\begin{equation}
\mathcal{L}_{\text{VAE}}^{\text{total}} = \mathcal{L}_{\text{recon}} + \beta \, \mathcal{L}_{\text{KL}} + \lambda \, \mathcal{L}_{\text{surr}} + \mathcal{L}_{\text{proto}}.
\label{eq:vae_total}
\end{equation}
For the full VAE configuration, we set $\beta = 0.001$, $\lambda = 0.3$, $\gamma_{\text{prox}} = 0.3$, and $\gamma_{\text{dist}} = 0.001$. The KL weight was kept small ($\beta = 0.001$) to avoid smoothing away subtle pathological features: low-$\beta$ VAEs trade latent compression for reconstruction fidelity \cite{alemi2018fixing}, and small KL weights ($\lambda_{\text{KL}} = 0.01$) are likewise used for the HumanML3D learned motion latent space~\cite{guo2022generating}. The surrogate weight was selected from a sweep over $\lambda \in \{0.1, 0.3, 0.5\}$ by latent class separation, and the class-prototype proximity and distance weights from a log-scale grid, $\gamma_{\text{prox}} \in [10^{-3}, 1]$ and $\gamma_{\text{dist}} \in [10^{-3}, 10^{-1}]$, ranked by downstream DTW and ROM error.

\begin{figure*}[!t]
\centering
\hspace*{4pt}%
\begin{minipage}[c]{0.134\textwidth}
  \centering\footnotesize
  \includegraphics[width=\linewidth,trim=24bp 26bp 44bp 55bp,clip]{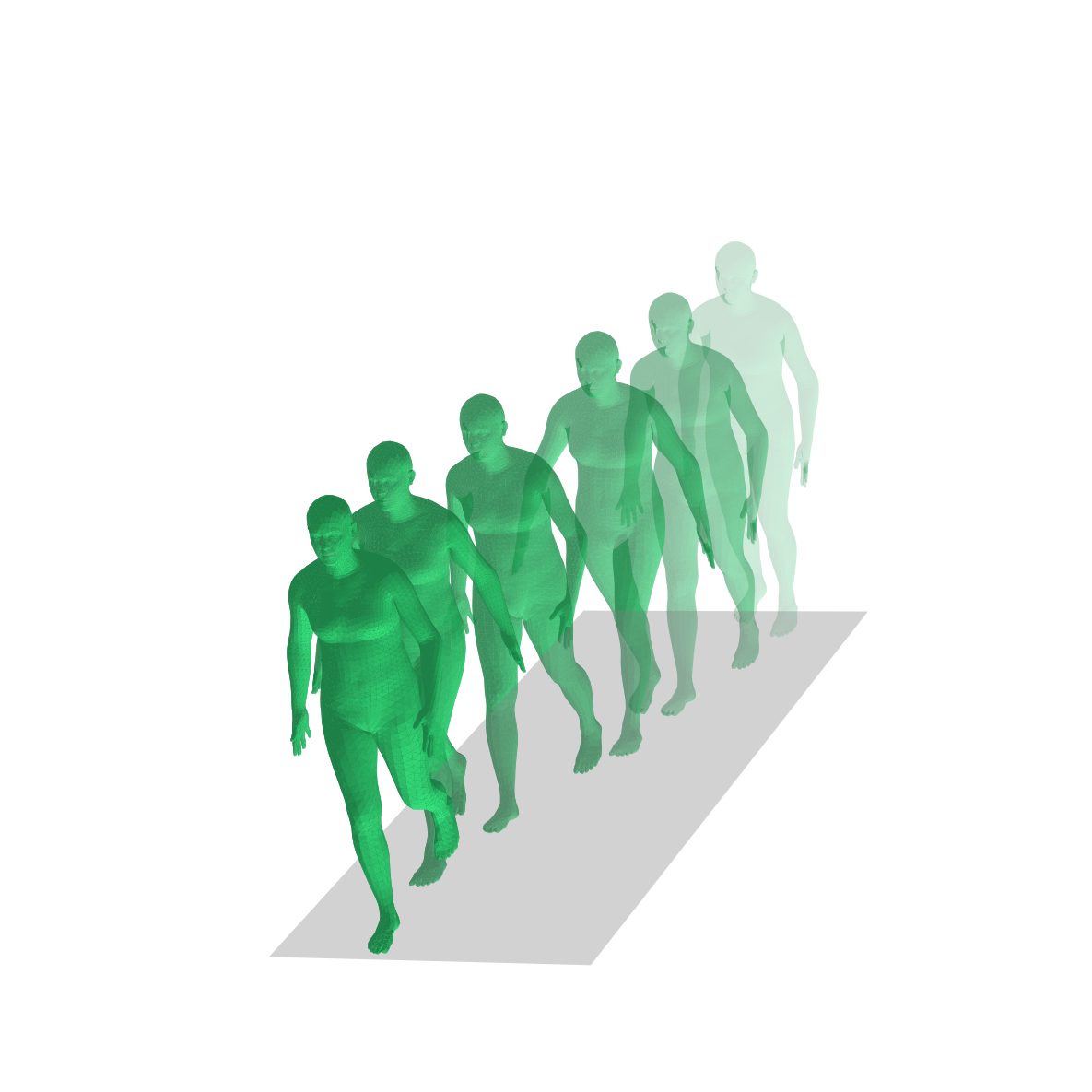}\par
  \textbf{UPDRS 0}\par\medskip
  \includegraphics[width=\linewidth,trim=24bp 26bp 44bp 55bp,clip]{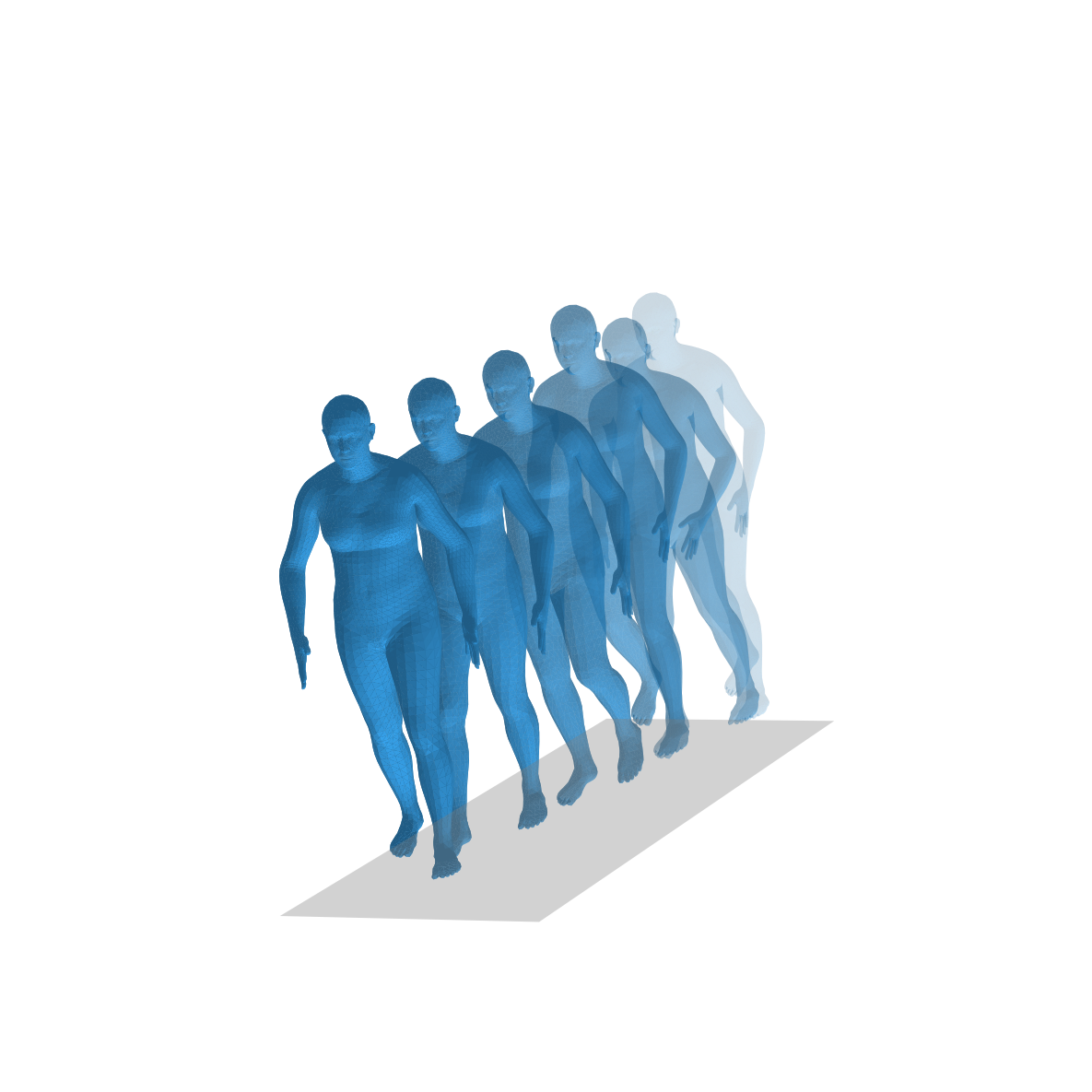}\par
  \textbf{UPDRS 1}
\end{minipage}\hspace{-4pt}\hfill
\begin{minipage}[c]{0.73\textwidth}
  \includegraphics[width=\linewidth]{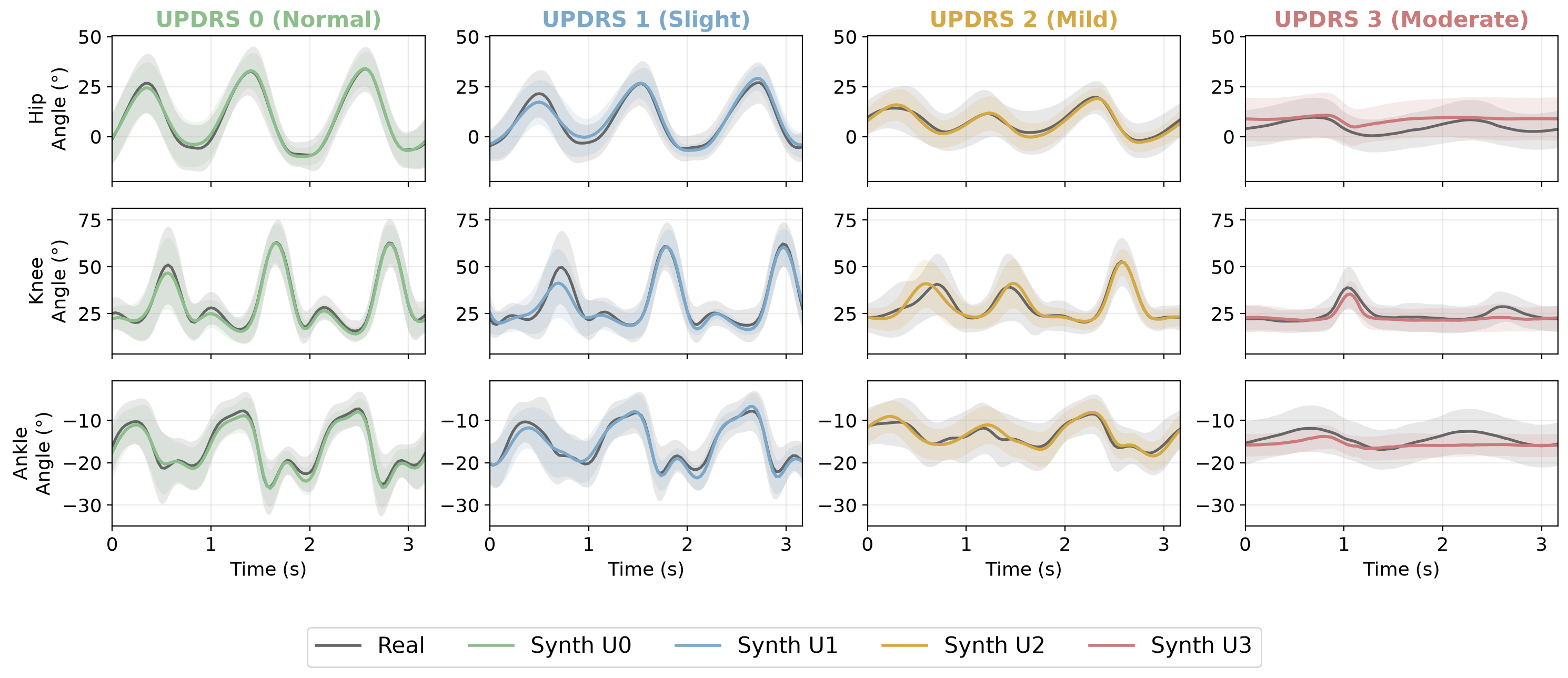}
\end{minipage}\hfill
\begin{minipage}[c]{0.134\textwidth}
  \centering\footnotesize
  \includegraphics[width=\linewidth,trim=38bp 26bp 30bp 55bp,clip]{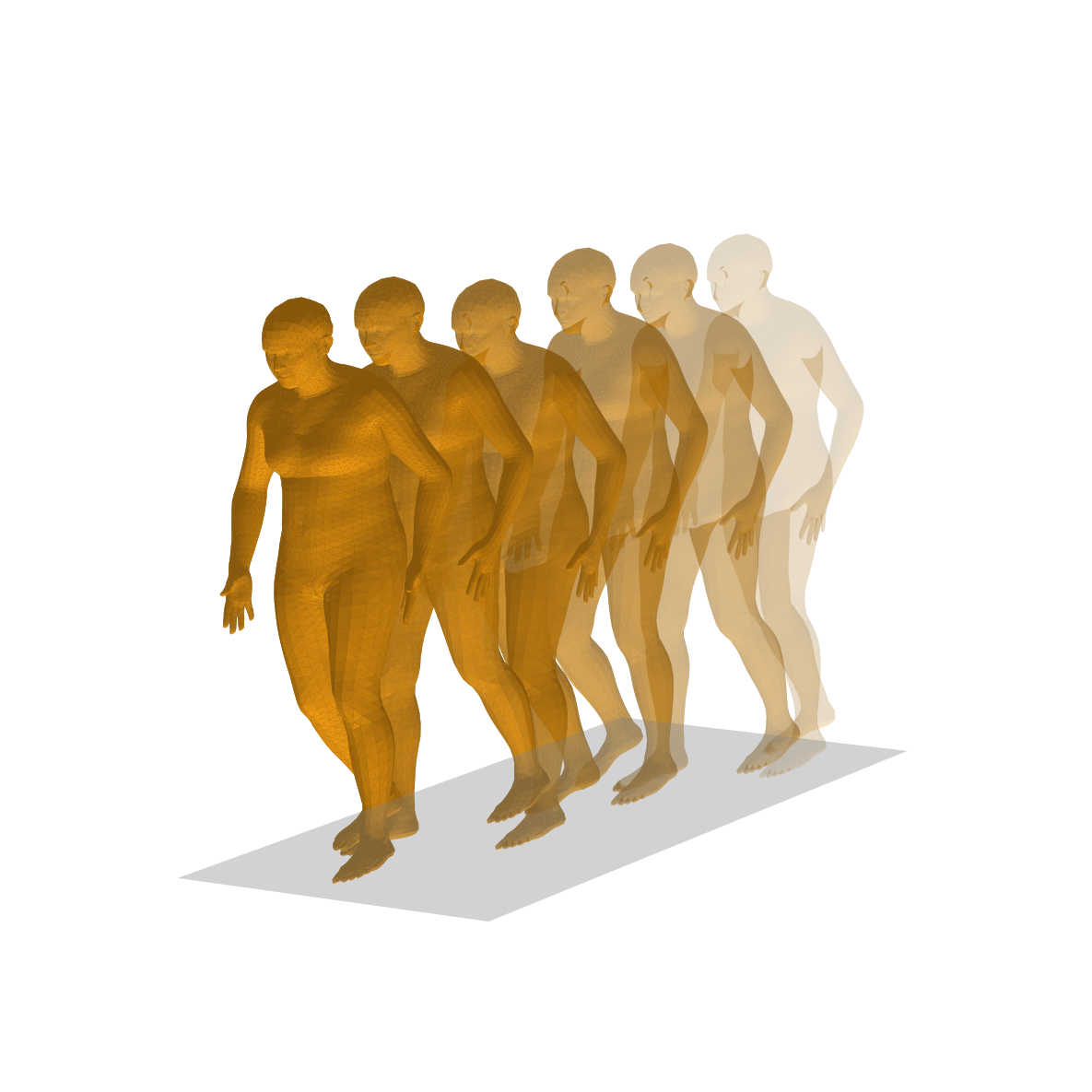}\par
  \textbf{UPDRS 2}\par\medskip
  \includegraphics[width=\linewidth,trim=38bp 26bp 30bp 55bp,clip]{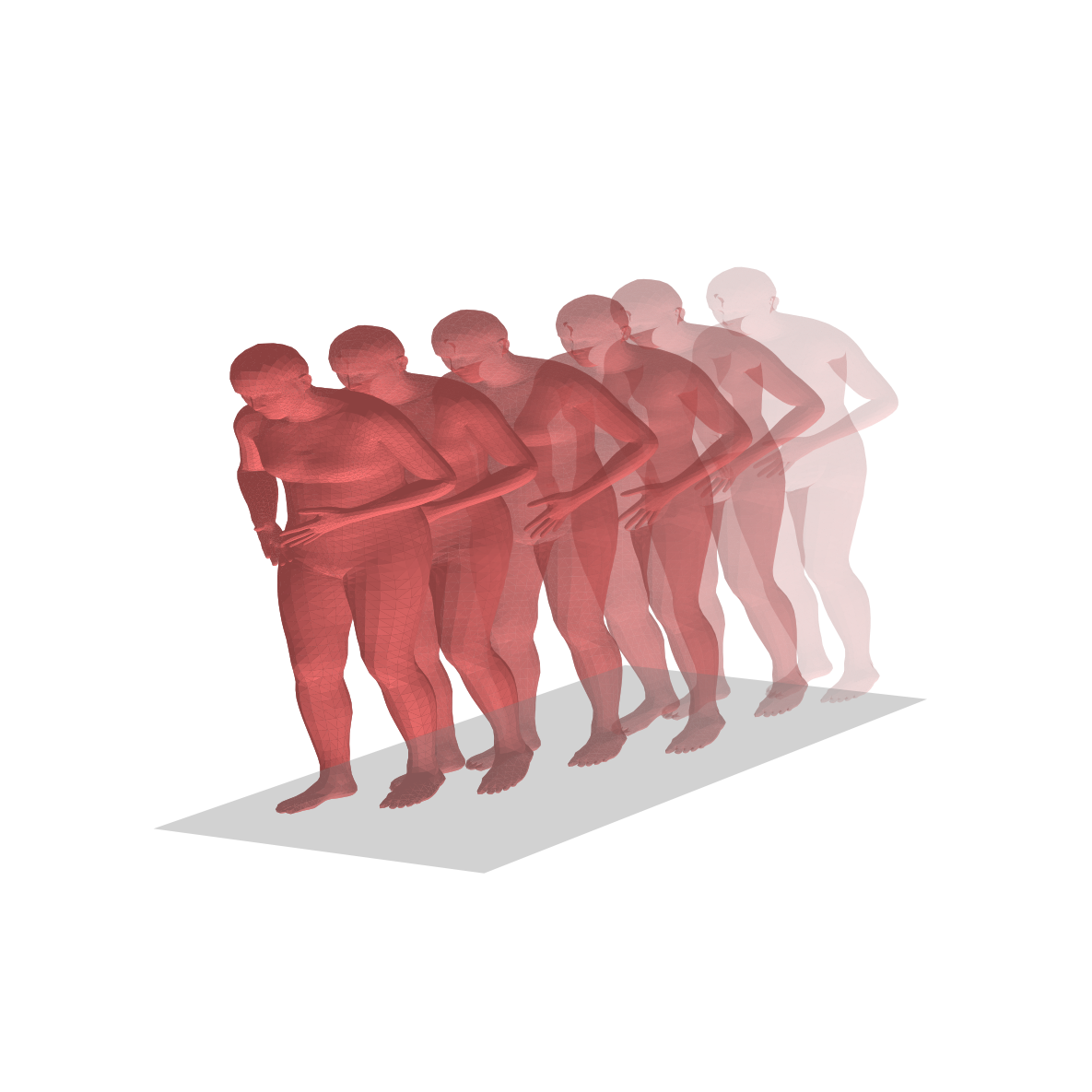}\par
  \textbf{UPDRS 3}
\end{minipage}
\caption{Per-class sagittal joint angle waveforms for the hip, knee, and ankle
across UPDRS scores 0--3. Real (gray) and synthetic (colored) gait are
phase-aligned on the left knee. The side panels illustrate a generated gait at each UPDRS score.}
\label{fig:waveforms}
\end{figure*}

\subsubsection{\textbf{Stage 2}: Latent Diffusion Transformer}
%The second stage operates on the frozen VAE latent space $\mathbf{z} \in \mathbb{R}^{64 \times 24}$, learning to generate class-conditioned samples through a denoising diffusion process~\cite{ho2020denoising}. The forward process gradually adds Gaussian noise to a clean latent $\mathbf{z}_0$ over $T=500$ timesteps, producing a sequence of increasingly noisy samples $\{\mathbf{z}_t\}_{t=0}^T$. The reverse process learns to denoise step-by-step, recovering $\mathbf{z}_0$ from $\mathbf{z}_T \sim~\mathcal{N}(\mathbf{0}, \mathbf{I})$. At each timestep, the learned denoising distribution is:
For each training window, the frozen VAE provides a clean latent $\mathbf{z}_0\in\mathbb{R}^{64\times24}$. We sample a timestep $t$ from the $T=500$-step DDPM schedule~\cite{ho2020denoising} and form the noisy latent directly:
\begin{equation}
\mathbf{z}_t = \sqrt{\bar\alpha_t}\,\mathbf{z}_0
  + \sqrt{1-\bar\alpha_t}\,\boldsymbol\epsilon,
\quad \boldsymbol\epsilon\sim\mathcal{N}(\mathbf{0},\mathbf{I}),
\end{equation}
where $\bar\alpha_t$ is the cumulative product of the schedule coefficients $\alpha_i=1-\beta_i$ through step $t$.

Following MDM~\cite{tevet2022humanmdm}, we adopt an $\mathbf{x}_0$-prediction objective rather than noise prediction. Given the noisy latent at the sampled timestep $t$, the model predicts the clean latent $\hat{\mathbf{z}}_0 = G_\theta(\mathbf{z}_t, t, \mathbf{c})$, where $\mathbf{c}$ is the conditioning vector. This formulation enables range-of-motion (ROM) supervision to be computed on the decoded output $\hat{\mathbf{x}}_0 = \text{VAE}_{\text{dec}}(\hat{\mathbf{z}}_0)$, directly supervising the kinematic amplitude of each generated gait window. The training objective combines the diffusion loss with a velocity smoothness term and ROM guidance:
\begin{equation}
\begin{aligned}
\mathcal{L}_{\mathrm{diff}}
 &= \mathbb{E}_{t,\mathbf{z}_0,\boldsymbol{\epsilon}}\!
       \bigl[\|\mathbf{z}_0-G_\theta(\mathbf{z}_t,t,\mathbf{c})\|_2^2 \\
 &\quad +\lambda_v\|\Delta\hat{\mathbf{z}}_0-\Delta\mathbf{z}_0\|_2^2\bigr]
       +w_{\mathrm{ROM}}\mathcal{L}_{\mathrm{ROM}}.
\end{aligned}
\label{eq:diff_loss}
\end{equation}
where $\Delta \mathbf{z}$ denotes the first-order temporal difference in latent space (weight $\lambda_v = 0.1$), and $\mathcal{L}_{\text{ROM}}$ is the L1 error between the per-class batch mean of the six sagittal leg joint ranges of motion (hip, knee, ankle, left/right) of the decoded output and the clinical target $\mathbf{t}_{\text{ROM}}^{(c)}$ computed from real training data (weight $w_{\text{ROM}} = 0.1$).

The denoising network $G_\theta$ is a Diffusion Transformer (DiT) with adaptive layer normalization (AdaLN-Zero) blocks~\cite{peebles2023scalable}. The architecture consists of 4 transformer layers with 4 attention heads and 256-dimensional embeddings. Each block modulates its internal parameters (scale, shift, gate) based on a timestep embedding and a class conditioning vector, enabling the model to adapt its denoising behavior to both the noise level and the target UPDRS severity.

Conditioning is provided by a learned embedding of the UPDRS class $c_p \in \{0, 1, 2, 3\}$, projected to 256 dimensions, forming the conditioning vector $\mathbf{c} = \text{MLP}(\text{Emb}(c_p))$. During training, classifier-free guidance (CFG)~\cite{ho2022classifier} is applied by randomly dropping the conditioning with probability 25\%, replacing it with a learned null token. At inference, the guidance scale $s$ controls the trade-off between sample diversity and condition adherence:
\begin{equation}
\hat{\mathbf{z}}_0
 = G_\theta(\mathbf{z}_t,t,\emptyset) 
  +s\,\bigl(G_\theta(\mathbf{z}_t,t,\mathbf{c})
                    -G_\theta(\mathbf{z}_t,t,\emptyset)\bigr)
\label{eq:cfg}
\end{equation}
where $s > 1$ amplifies the conditioning signal. We use $s =~1.5$ as the default guidance scale.

\subsubsection{Inference}
To generate a new gait sequence, we choose a UPDRS score and start with Gaussian noise in the VAE's latent space. The DiT gradually removes noise over 500 steps~\cite{ho2020denoising}. At each step, it makes one prediction with the chosen score and one without it. Classifier-free guidance (Eq.~\eqref{eq:cfg}) uses the difference between the two predictions to steer the result toward the chosen severity. The DDPM sampler then uses this guided prediction $\hat{\mathbf{z}}_0$ and the current noisy representation $\mathbf{z}_t$ to draw the next, less noisy representation:
\begin{equation}
\mathbf{z}_{t-1} \sim
\mathcal{N}\bigl(\boldsymbol{\mu}_\theta(\mathbf{z}_t,\hat{\mathbf{z}}_0),
                 \tilde{\beta}_t \mathbf{I}\bigr).
\end{equation}
The main generation run uses a guidance scale of $1.5$ and a diffusion temperature of $1.0$. After the last step, the trained VAE decoder converts the final representation into a full-body gait sequence.

\section{Results}

%We evaluate GaitDiffusion on held-out subjects from the four CARE-PD cohorts.

We evaluated GaitDiffusion's gait-conditioned generation quality, compared to other literature baselines, and evaluated the contribution of each architectural component (e.g., the inclusion of the ROM guidance) to the overall performance---see Table~\ref{tab:protocols} for experiment details. %For reproducibility, the code and the scripts to run the model in inference and to train with the databases can be found in the \url{https://github.com/dbenasco/gait-diffusion} 
%\mbox{\href{https://github.com/dbenasco/gait-diffusion}{GaitDiffusion GitHub repository}}.

\subsection{Generation Quality}
Figure~\ref{fig:waveforms} shows GaitDiffusion-generated mean trajectories. They follow the real trajectories quite accurately for UPDRS~0--2 and exhibit a performance decline for UPDRS~3. We checked whether the generated legs move like real legs at each level of gait impairment, and whether the model captures the variety seen in real walking. Table~\ref{tab:rom} reports sagittal hip, knee, and ankle results by UPDRS class. We pool both legs after phase-aligning the right leg to the left and use VAE reconstructions of real windows as the reference. ROM is reported in degrees as mean $\pm$ standard deviation across windows, and Err is the signed relative ROM error. DTW compares real and synthetic class-mean waveforms and is reported with bootstrap standard deviations. For each class, we compute the absolute relative error between the real and synthetic mean lower-limb ROM, averaging hip, knee, and ankle ROM before taking the relative error. The mean of the four class errors is $5.3\%$. Class-mean DTW ranges from $0.292$ to $0.505$ for classes 0--2. DTW is highest for UPDRS~3 ($1.180$), which suffers from a data bottleneck (158 evaluation windows, vs.\ $742$--$1546$ for U0--U2) and heterogeneous gait patterns present in the most advanced PD levels. ROM decreases monotonically with severity ($44.84 > 39.06 > 27.43 > 16.26$\textdegree), confirming that UPDRS conditioning propagates correctly through the latent space.

\begin{table}[t]
\centering
\caption{Per-joint lower-limb range of motion (ROM) and dynamic time warping (DTW) by UPDRS class.}
\label{tab:rom}
\footnotesize
\setlength{\tabcolsep}{2pt}
\begin{tabular}{l cccc}
\hline
 & Hip & Knee & Ankle & \textbf{Mean} \\
\hline
\multicolumn{5}{l}{\textbf{UPDRS 0 (Normal)}} \\
DTW & $0.411{\pm}0.026$ & $0.494{\pm}0.033$ & $0.181{\pm}0.012$ & $0.362{\pm}0.024$ \\
Real ROM & $51.58{\pm}10.45$ & $63.70{\pm}18.72$ & $28.19{\pm}10.20$ & $47.82{\pm}13.12$ \\
Synth. ROM & $52.26{\pm}1.95$ & $58.11{\pm}2.60$ & $24.15{\pm}1.34$ & $44.84{\pm}1.96$ \\
Err (\%) & $+1.3 \pm 7.5$ & $-8.7 \pm 5.2$ & $-14.3 \pm 5.6$ & $-7.2 \pm 6$ \\
\hline
\multicolumn{5}{l}{\textbf{UPDRS 1 (Slight)}} \\
DTW & $0.524{\pm}0.027$ & $0.720{\pm}0.030$ & $0.271{\pm}0.009$ & $0.505{\pm}0.022$ \\
Real ROM & $42.96{\pm}9.49$ & $58.92{\pm}16.40$ & $24.95{\pm}10.18$ & $42.27{\pm}12.02$ \\
Synth. ROM & $41.88{\pm}1.75$ & $53.20{\pm}2.00$ & $22.09{\pm}1.35$ & $39.06{\pm}1.70$ \\
Err (\%) & $-2.5 \pm 4.7$ & $-9.7 \pm 3.2$ & $-11.4 \pm 4.2$ & $-7.8 \pm 3.9$ \\
\hline
\multicolumn{5}{l}{\textbf{UPDRS 2 (Mild)}} \\
DTW & $0.203{\pm}0.018$ & $0.504{\pm}0.029$ & $0.170{\pm}0.017$ & $0.292{\pm}0.021$ \\
Real ROM & $29.10{\pm}11.17$ & $42.07{\pm}18.59$ & $16.47{\pm}8.05$ & $29.22{\pm}12.60$ \\
Synth. ROM & $27.67{\pm}1.67$ & $40.07{\pm}2.22$ & $14.56{\pm}1.42$ & $27.43{\pm}1.77$ \\
Err (\%) & $-4.9 \pm 6.8$ & $-4.7 \pm 8.2$ & $-11.6 \pm 7.5$ & $-7.1 \pm 7.2$ \\ 
\hline
\multicolumn{5}{l}{\textbf{UPDRS 3 (Moderate)}} \\
DTW & $1.425{\pm}0.231$ & $1.210{\pm}0.102$ & $0.907{\pm}0.091$ & $1.180{\pm}0.141$ \\
Real ROM & $15.96{\pm}7.68$ & $23.59{\pm}11.39$ & $8.71{\pm}3.66$ & $16.09{\pm}7.58$ \\
Synth. ROM & $14.37{\pm}2.61$ & $25.27{\pm}5.11$ & $9.13{\pm}1.90$ & $16.26{\pm}3.20$ \\
Err (\%) & $-9.9 \pm 35.7$ & $+7.1 \pm 42.7$ & $+4.8 \pm 34.3$ & $+0.6 \pm 37.4$ \\
\hline
\end{tabular}
\end{table}

\begin{table}[hbtp!]
\centering
\caption{Distributional and generalization metrics per UPDRS class.}
\label{tab:dist}
\footnotesize
\setlength{\tabcolsep}{2pt}
\begin{tabular}{l c c c c c}
\hline
UPDRS class & Prec.$\uparrow$ & Recall$\uparrow$ & Div.& TRTR $\uparrow$ & TRTS $\uparrow$ \\
\hline
UPDRS 0 & 0.837 & 0.189 & 0.719 & 86.9 & 55.8 \\
UPDRS 1 & 0.788 & 0.144 & 0.739 & 80.6 & 93.5 \\
UPDRS 2 & 0.649 & 0.131 & 0.678 & 80.1 & 90.4 \\
UPDRS 3 & 0.091 & 0.222 & 0.649 & 54.8 & 97.7 \\
\hline
Overall & 0.556 & 0.199 & 1.227 & 81.3 & 84.4 \\
\hline
\end{tabular}
\end{table}
Finally, Table~\ref{tab:dist} reports an overall latent-space TRTS of $84.4\%$. Per-class TRTS ranges from $90.4\%$ to $97.7\%$ for U1--U3 and is $55.8\%$ for U0. TRTS exceeds TRTR for U1--U3, consistent with the narrower within-class variation seen in the diversity metric. %The overall pooled diversity ratio is $1.227$. %The pooled distances include pairs from different severity classes. 
Within each class, the ratios are $0.649$--$0.739$, and pooled recall is $0.199$. Together, the within-class ratios and recall indicate limited coverage of real gait in the VAE-learnt feature space.

\subsection{Comparison with SOTA baselines}
\label{sec:gaitgen}
We compared how much the body moves, how much the arms swing, and how
upright the trunk is using different literature approaches. Table~\ref{tab:gaitgen} compares both GaitDiffusion evaluations with the published GAITGen benchmark~\cite{adeli2025gaitgen}. Both GaitDiffusion evaluations use 1,000 generated windows per UPDRS score. AVE is reported in squared standardized units using GAITGen's
position standard deviation of $0.0804$\,m.
%We compare our model with published methods on three features of walking: how much the body moves, how much the arms swing, and how upright the trunk is. Table~\ref{tab:gaitgen} summarizes GaitDiffusion motion metrics evaluation, with the two experimental protocols: 1) train on the four cohorts (BMCLab, PD-GaM, 3DGait, and T-SDU-PD) split into train and test subjects and 2) train only with PD-GaM cohort and test on held-out subjects from the same cohort (to be comparable with previous literature). The table also shows the published PD-GaM benchmark values extracted from~\cite{adeli2025gaitgen}. The PD-GaM-only run provides a comparison within the benchmark cohort, and the four-cohort run shows the performance of the model used in the main CARE-PD evaluation. For the PD-GaM-only row, we evaluate the checkpoint on 2,646 real windows from eight held-out PD-GaM subjects. For the four-cohort row, we evaluate the ROM-supervised checkpoint on 3,634 real windows from 24 held-out subjects across CARE-PD. Both rows use 1,000 generated windows per UPDRS class and the same GAITGen metric definitions. AVE uses squared standardized units ($z^2$) with GAITGen's position standard deviation of $0.0804$\,m.
Both GaitDiffusion protocols use fixed 3.2\,s windows and neutral SMPL retargeting. Both yield higher AVE and AAMD and lower ASMD than the published GAITGen values. The PD-GaM holdout includes 50 U3 windows from one subject.

\begin{table}[hbtp!]
\centering
\caption{Motion metrics for the PD-GaM benchmark and both GaitDiffusion protocols.}
\label{tab:gaitgen}
\footnotesize
\setlength{\tabcolsep}{1.5pt}
\begin{tabular}{@{}lccc@{}}
\hline
Method & AVE ($z^2$) $\downarrow$ & AAMD $\downarrow$ & ASMD $\downarrow$  \\
\hline
StableMoFusion~\cite{huang2024stablemofusion} & 1.437 & 1.568 & 0.201  \\
MMM~\cite{pinyoanuntapong2024mmm} & 1.037 & 0.791 & 0.118  \\
SnapMoGen~\cite{guo2025snapmogen} & 0.745 & 0.526 & 0.166  \\
MoMask~\cite{guo2023momask} & 0.898 & 0.440 & 0.106  \\
GAITGen~\cite{adeli2025gaitgen} & 0.194 & 0.096 & 0.048  \\
\hline
GaitDiffusion (PD-GaM only) & 0.298 & 0.407 & 0.011 \\
GaitDiffusion (four cohorts) & 0.302 & 0.375 & 0.006 \\
\hline
\end{tabular}
\end{table}

\subsection{Components Ablation}
To assess the contribution of diffusion and ROM supervision, we compare
VAE-only sampling, DiT without ROM supervision, and the full model
(Table~\ref{tab:ablation}). The VAE-only baseline decodes samples from a
fitted latent distribution for each UPDRS gait score.

%We compare three versions of our model to see what the diffusion stage adds and whether the range-of-motion loss helps the joints move through angles closer to those seen in real gait. Table~\ref{tab:ablation} compares VAE-only sampling, the DiT without ROM supervision, and the full GaitDiffusion model. The VAE-only baseline decodes samples from fitted per-class latent distributions. Its row reports the original baseline run.

\begin{table}[!ht]
\centering
\caption{Component ablation on the four-cohort split.}
\label{tab:ablation}
\footnotesize
\setlength{\tabcolsep}{1.2pt}
\begin{tabular}{lcccccccc}
\hline
 & \multicolumn{4}{c}{DTW by class} & Mean & \multicolumn{2}{c}{ROM} & TRTS$\uparrow$  \\
\cline{2-5}\cline{7-8}
Variant & U0$\downarrow$ & U1$\downarrow$ & U2$\downarrow$ & U3$\downarrow$ & DTW$\downarrow$ & order & err. $\downarrow$ & \\
\hline
VAE-only & 0.883 & 0.642 & 0.378 & 0.858 & 0.690 & \checkmark & 24.8\% & 37.5\%  \\
DiT no ROM & 0.281 & 0.163 & 0.277 & 1.067 & 0.447 & \checkmark & 20.6\% & 83.9\%  \\
GaitDiffusion & 0.362 & 0.505 & 0.292 & 1.180 & 0.585 & \checkmark & 5.3\% & 84.4\%  \\
\hline
\end{tabular}
\end{table}

\subsection{Results summary findings}
GaitDiffusion reproduced the decline in mean lower-limb excursion across
UPDRS scores. Adding diffusion to the VAE improved waveform agreement and
severity conditioning (Table~\ref{tab:ablation}). ROM supervision further
reduced mean excursion error from $20.6\%$ to $5.3\%$, while waveform DTW
rose from $0.447$ to $0.585$. The loss targets peak-to-peak excursion, so
waveform shape and peak timing can still differ from real gait. At UPDRS~0, knee ROM varied less across generated windows than across VAE
reconstructions of real gait (SD $2.60^\circ$ versus $18.72^\circ$,
Table~\ref{tab:rom}). Low latent-space recall also indicates limited coverage
(Table~\ref{tab:dist}). The ROM loss can be satisfied by a narrow range of
excursions, and guidance may favor gait patterns typical of each score.

The classifier assigned the requested score to only 55.8\% of synthetic UPDRS~0 windows (Table~\ref{tab:dist}). Nearly all misclassified synthetic UPDRS~0 windows were assigned UPDRS~1, possibly because reduced knee and ankle excursions make them resemble UPDRS~1 gait. UPDRS~3 had the lowest precision ($0.091$), placing about 9\% of generated windows within real gait neighborhoods in the VAE feature space. The
classifier assigned the requested score to 97.7\% of synthetic UPDRS~3
windows (Table~\ref{tab:dist}), possibly recognizing reduced joint
excursion and velocity. Hip underestimation offset knee and ankle overestimation,
yielding a mean signed ROM error of $+0.6\%$. Low reference ROM
amplifies errors expressed as percentages, contributing to the reported
spread of $\pm37.4$ percentage points (Table~\ref{tab:rom}). The 158
real windows came from three participants, so individual gait patterns can
strongly influence both the ROM reference and the estimated neighborhoods.

Against the published GAITGen scores, GaitDiffusion had comparable performance with the state-of-the-art. It had smaller posture error and larger errors in
joint-position variability and arm swing (Table~\ref{tab:gaitgen}). ROM supervision targets the legs, so the model learns arm swing indirectly from the data. Differences in windowing, retargeting, and severity composition limit direct comparison.

\section{Conclusion}
GaitDiffusion showed stable Parkinson-level conditioned gait generation. On the four-cohort CARE-PD split, mean sagittal lower-limb ROM decreased with severity ($44.84^\circ > 39.06^\circ > 27.43^\circ > 16.26^\circ$), and the decoded-motion ROM loss improved the agreement of class-mean amplitudes with real gait. The proposed architecture provides a competitive method to non-diffusion state-of-the-art approaches while providing a more parsimonious, easy-to-train, and extendable
model, as its continuous latent representation enables differentiable biomechanical supervision, such as ROM supervision or any other physical constraints.

Generation for UPDRS~3 remains limited by the small number of real evaluation windows ($n=158$ in the four-cohort evaluation). Future work will test whether adding synthetic samples improves severity estimation on held-out patients, and whether adding subject-level covariates enables patient-specific gait generation and validation in assistive control.

%\noindent\textbf{Reproducibility statement.} We provide \textit{GaitDiffusion} code and the scripts to run the model in inference and to train with the databases.

%\section*{Acknowledgment}
%This work has been partially supported by the DeepSelf project, Deutsche Forschungsgemeinschaft (DFG) under the Priority Programme 'The Active Self' (SPP 2134), grant number 467045002. DB was funded by the JAE-intro program, Spanish National Research Council. DRC was funded by the Momentum program, Spanish National Research Council.
\bibliographystyle{IEEEtran}
\bibliography{references}

@article{zhang2024motiondiffuse,
  title={Motiondiffuse: Text-driven human motion generation with diffusion model},
  author={Zhang, Mingyuan and Cai, Zhongang and Pan, Liang and Hong, Fangzhou and Guo, Xinying and Yang, Lei and Liu, Ziwei},
  journal={IEEE transactions on pattern analysis and machine intelligence},
  volume={46},
  number={6},
  pages={4115--4128},
  year={2024},
  publisher={IEEE}
}

@inproceedings{chavarrias2025adaptive,
  title={Adaptive torque control of exoskeletons under spasticity conditions via reinforcement learning},
  author={Chavarr{\'\i}as, Andr{\'e}s and Rodriguez-Cianca, David and Lanillos, Pablo},
  booktitle={2025 International Conference On Rehabilitation Robotics (ICORR)},
  pages={705--711},
  year={2025},
  organization={IEEE}
}

@inproceedings{adeli2025carepd,
 author = {Adeli, Vida and Klabu\v{c}ar, Ivan and Rajabi, Javad and Filtjens, Benjamin and Mehraban, Soroush and Wang, Diwei and Hoang, Trung Hieu and Do, Minh and Seo, Hyewon and MULLER, Candice and Coelho, Daniel and de Oliveira, Claudia and Ginis, Pieter and Gilat, Moran and Nieuwboer, Alice and Spildooren, Joke and Mckay, J. and Kwon, Hyeokhyen and Clifford, Gari and Esper, Christine and Factor, Stewart and Genias, Imari and Dadashzadeh, Amirhossein and Shum, Leia and Whone, Alan and Mirmehdi, Majid and Iaboni, Andrea and Taati, Babak},
 booktitle = {Advances in Neural Information Processing Systems},
 editor = {D. Belgrave and C. Zhang and H. Lin and R. Pascanu and P. Koniusz and M. Ghassemi and N. Chen},
 pages = {},
 publisher = {Curran Associates, Inc.},
 title = {Care-PD: A Multi-Site Anonymized Clinical Dataset for Parkinson’s Disease Gait Assessment},
 volume = {38},
 year = {2025}
}

@article{loper2015smpl,
author = {Loper, Matthew and Mahmood, Naureen and Romero, Javier and Pons-Moll, Gerard and Black, Michael J.},
title = {SMPL: a skinned multi-person linear model},
year = {2015},
issue_date = {November 2015},
publisher = {Association for Computing Machinery},
address = {New York, NY, USA},
volume = {34},
number = {6},
issn = {0730-0301},
url = {https://doi.org/10.1145/2816795.2818013},
doi = {10.1145/2816795.2818013},
journal = {ACM Trans. Graph.},
month = nov,
articleno = {248},
numpages = {16}
}

@misc{adeli2025gaitgen,
      title={GAITGen: Disentangled Motion-Pathology Impaired Gait Generative Model -- Bringing Motion Generation to the Clinical Domain}, 
      author={Vida Adeli and Soroush Mehraban and Majid Mirmehdi and Alan Whone and Benjamin Filtjens and Amirhossein Dadashzadeh and Alfonso Fasano and Andrea Iaboni and Babak Taati},
      year={2025},
      eprint={2503.22397v3},
      archivePrefix={arXiv},
      primaryClass={cs.CV},
      url={https://arxiv.org/abs/2503.22397v3},
}

@article{huang2024stablemofusion,
  author={Huang, Yiheng and Yang, Hui and Luo, Chuanchen and Wang, Yuxi and Xu, Shibiao and Zhang, Zhaoxiang and Zhang, Man and Peng, Junran},
  title={{StableMoFusion}: Towards Robust and Efficient Diffusion-based Motion Generation Framework},
  journal={arXiv preprint arXiv:2405.05691},
  year={2024},
}

@inproceedings{pinyoanuntapong2024mmm,
  author={Pinyoanuntapong, Ekkasit and Wang, Pu and Lee, Minwoo and Chen, Chen},
  title={{MMM}: Generative Masked Motion Model},
  booktitle={Proceedings of the IEEE/CVF Conference on Computer Vision and Pattern Recognition},
  pages={1546--1555},
  year={2024},
}

@inproceedings{guo2025snapmogen,
  author={Guo, Chuan and Hwang, Inwoo and Wang, Jian and Zhou, Bing},
  title={{SnapMoGen}: Human Motion Generation from Expressive Texts},
  booktitle={Advances in Neural Information Processing Systems},
  volume={38},
  year={2025},
}

@ARTICLE{rezvani2025diffusegaitnet,
  author={Rezvani, Arshak and Ravansalar, Nasrin and Akhaee, Mohammad Ali and Greenshaw, Andrew J. and Greiner, Russell and Mirian, Maryam S. and Yousefnezhad, Muhammad and McKeown, Martin J.},
  journal={IEEE Transactions on Neural Systems and Rehabilitation Engineering}, 
  title={DiffuseGaitNet: Improving Parkinson’s Disease Gait Severity Assessment With a Diffusion Model Framework}, 
  year={2025},
  volume={33},
  number={},
  pages={2858-2869},
  doi={10.1109/TNSRE.2025.3589074}}

@misc{morlock2020madvae,
	title = {{MAD}-{VAE}: {Manifold} {Awareness} {Defense} {Variational} {Autoencoder}},
	shorttitle = {{MAD}-{VAE}},
	url = {http://arxiv.org/abs/2011.01755},
	doi = {10.48550/arXiv.2011.01755},
	urldate = {2026-07-02},
	publisher = {arXiv},
	author = {Morlock, Frederick and Wang, Dingsu},
	month = oct,
	year = {2020},
	note = {arXiv:2011.01755 [cs.CR]},
}

@article{ho2020denoising,
    title={Denoising Diffusion Probabilistic Models},
    author={Jonathan Ho and Ajay Jain and Pieter Abbeel},
    year={2020},
    journal={arXiv preprint arxiv:2006.11239}
}

@inproceedings{peebles2023scalable,
  title={Scalable diffusion models with transformers},
  author={Peebles, William and Xie, Saining},
  booktitle={Proceedings of the IEEE/CVF international conference on computer vision},
  pages={4195--4205},
  year={2023}
}

@article{ho2022classifier,
  title={Classifier-Free Diffusion Guidance},
  author={Ho, Jonathan and Salimans, Tim},
  journal={arXiv preprint arXiv:2207.12598},
  year={2022}
}

@article{mirelman2019gait,
  title={Gait impairments in Parkinson's disease},
  author={Mirelman, Anat and Bonato, Paolo and Camicioli, Richard and Ellis, Terry D and Giladi, Nir and Hamilton, Jamie L and Hass, Chris J and Hausdorff, Jeffrey M and Pelosin, Elisa and Almeida, Quincy J},
  journal={The Lancet Neurology},
  volume={18},
  number={7},
  pages={697--708},
  year={2019},
  publisher={Elsevier}
}

@inproceedings{petrovich2021actor,
  title={Action-conditioned 3D human motion synthesis with transformer VAE},
  author={Petrovich, Mathis and Black, Michael J and Varol, G{\"u}l},
  booktitle={Proceedings of the IEEE/CVF International Conference on Computer Vision},
  pages={10985--10995},
  year={2021}
}

@inproceedings{guo2023momask,
  title={Momask: Generative masked modeling of 3d human motions},
  author={Guo, Chuan and Mu, Yuxuan and Javed, Muhammad Gohar and Wang, Sen and Cheng, Li},
  booktitle={Proceedings of the IEEE/CVF Conference on Computer Vision and Pattern Recognition},
  pages={1900--1910},
  year={2024}
}

@misc{tevet2022humanmdm,
	title = {Human {Motion} {Diffusion} {Model}},
	url = {http://arxiv.org/abs/2209.14916},
	doi = {10.48550/arXiv.2209.14916},
	urldate = {2026-07-02},
	publisher = {arXiv},
	author = {Tevet, Guy and Raab, Sigal and Gordon, Brian and Shafir, Yonatan and Cohen-Or, Daniel and Bermano, Amit H.},
	month = oct,
	year = {2022},
	note = {arXiv:2209.14916 [cs.CV]},
}

@inproceedings{guo2022generating,
  title={Generating diverse and natural 3d human motions from text},
  author={Guo, Chuan and Zou, Shihao and Zuo, Xinxin and Wang, Sen and Ji, Wei and Li, Xingyu and Cheng, Li},
  booktitle={Proceedings of the IEEE/CVF conference on computer vision and pattern recognition},
  pages={5152--5161},
  year={2022}
}

@misc{kingma2022VAE,
      title={Auto-Encoding Variational Bayes}, 
      author={Diederik P Kingma and Max Welling},
      year={2022},
      eprint={1312.6114},
      archivePrefix={arXiv},
      primaryClass={stat.ML},
      url={https://arxiv.org/abs/1312.6114}, 
}

@article{tan2025gaitdynamics,
	title = {{GaitDynamics}: {A} {Generative} {Foundation} {Model} for {Analyzing} {Human} {Walking} and {Running}},
	issn = {2693-5015},
	shorttitle = {{GaitDynamics}},
	url = {https://pmc.ncbi.nlm.nih.gov/articles/PMC11957236/},
	doi = {10.21203/rs.3.rs-6206222/v1},
	urldate = {2026-07-13},
	journal = {Research Square},
	author = {Tan, Tian and Van Wouwe, Tom and Werling, Keenon F. and Liu, C. Karen and Delp, Scott L. and Hicks, Jennifer L. and Chaudhari, Akshay S.},
	month = mar,
	year = {2025},
	pages = {rs.3.rs--6206222},
}

@article{dinesh2026generating,
  title={Generating Personalized Lower-Limb Kinematics Across Walking Speeds Using Subject-Conditioned Diffusion},
  author={Dinesh, Diya and Krieger, Adrian and Song, Changseob and Park, Dongho and Young, Aaron J and Kang, Inseung},
  journal={arXiv preprint arXiv:2607.07533},
  year={2026}
}

@inproceedings{wan2026diffusion,
  title={Diffusion-based personalized pathology disentanglement for impaired gait analysis},
  author={Wan, Xiaoyue and Zhao, Xu},
  booktitle={Proceedings of the AAAI Conference on Artificial Intelligence},
  volume={40},
  number={12},
  pages={9648--9656},
  year={2026}
}

@article{chandrasekaran2026llm,
  title={LLM-Conditioned Synthesis of Pathological Gaits via Structured Gait-Language Representations},
  author={Chandrasekaran, Mritula and Kachole, Sanket and Francik, Jarik and Makris, Dimitrios},
  journal={arXiv preprint arXiv:2606.06048},
  year={2026}
}

@article{bamani2026diffusiongait,
  title={Diffusion-Augmented Spatio-Temporal Graph Convolution for Clinical Gait and Motor Function Assessment},
  author={Bamani, Eran Beeri and Buzzatto, Joao and Krebs, Hermano Igo},
  journal={IEEE Transactions on Neural Systems and Rehabilitation Engineering},
  year={2026},
  publisher={IEEE}
}

@inproceedings{alemi2018fixing,
  title={Fixing a Broken {ELBO}},
  author={Alemi, Alexander A. and Poole, Ben and Fischer, Ian and Dillon, Joshua V. and Saurous, Rif A. and Murphy, Kevin},
  booktitle={International Conference on Machine Learning},
  pages={159--168},
  year={2018},
  organization={PMLR}
}

@article{zhang2017human,
  title={Human-in-the-loop optimization of exoskeleton assistance during walking},
  author={Zhang, Juanjuan and Fiers, Pieter and Witte, Kirby A. and Jackson, Rachel W. and Poggensee, Katherine L. and Atkeson, Christopher G. and Collins, Steven H.},
  journal={Science},
  volume={356},
  number={6344},
  pages={1280--1284},
  year={2017},
  publisher={AAAS}
}

@article{vallery2008reference,
  title={Reference trajectory generation for rehabilitation robots: Complementary limb motion estimation},
  author={Vallery, Heike and van Asseldonk, Edwin H. F. and Buss, Martin and van der Kooij, Herman},
  journal={IEEE Transactions on Neural Systems and Rehabilitation Engineering},
  volume={17},
  number={1},
  pages={23--30},
  year={2009},
  publisher={IEEE}
}

@inproceedings{benasco2026diffusionbasedgenerationgaittrajectories,
  title={Diffusion-Based Generation of Gait Trajectories},
  author={Benasco, Dami{\'a}n and Carballeira-Lopez, Juan and Ramos-Rojas, Jaime and Lora-Millan, Julio S. and Del-Ama, Antonio J. and Rodriguez-Cianca, David and Lanillos, Pablo},
  booktitle={International Conference on Neurorehabilitation (ICNR)},
  year={2026}
}

@article{david2023human,
  title={Human locomotion databases: a systematic review},
  author={David, Pinto-Fernandez and David, Rodriguez-Cianca and Diego, Torricelli and others},
  journal={IEEE journal of biomedical and health informatics},
  volume={28},
  number={3},
  pages={1716--1729},
  year={2023},
  publisher={IEEE}
}

\end{document}